\documentclass[letterpaper]{article}
\usepackage{aaai2027}

\usepackage[hyphens]{url}
\usepackage{graphicx}
\usepackage{natbib}
\usepackage{caption}
\usepackage{algorithm}
\usepackage{algorithmic}
\usepackage{booktabs}
\usepackage{amsmath}
\usepackage{amssymb}
\usepackage{multirow}

\usepackage{tabularx}

\graphicspath{{figures/}{../../figures/}{../../images/}}

\title{GeoHyper: A Geometry-Constrained Hypernetwork for Context-Conditioned LoRA Generation in Multimodal Jailbreak Defense}

\author{
    Xi Wang \;\;\;
    Songlei Jian\corresponding \;\;\;
    Yiming Zhang \;\;\;
    Xiaopeng Li \\
    Bin Ji \;\;\;
    Jun Ma \;\;\;
    Baosheng Wang \;\;\;
    Jie Yu\corresponding
}
\affiliations{
    National University of Defense Technology\\
    \{wx\_23ndt, jiansonglei, zhangyim, xiaopengli\}@nudt.edu.cn\\
    \{jibin, majun, bswang, yj\}@nudt.edu.cn
}

\begin{document}

\maketitle


\begin{abstract}
Despite advances in safety alignment, Vision-Language Models (VLMs) frequently fail to generalize across structurally diverse and evasive attack scenarios. While recent defenses use independently derived safety-reference signals to guide inference-time decisions, they remain vulnerable to diverse jailbreaks. We first conduct an empirical study and discover that complex multimodal attack-context variations significantly weaken the safety-reference signals used for defense decisions, motivating safety interventions derived directly from the joint image--text context rather than from an isolated reference signal. To address this limitation, we propose GeoHyper, the first multimodal jailbreak defense framework that learns to generate an adaptive LoRA update for each request from its full image--text context. GeoHyper learns this mapping through representation-level refusal redirection and benign preservation, while constraining the generated updates to a safety-oriented subspace. Extensive experiments across five VLMs and diverse multimodal jailbreak attacks demonstrate that GeoHyper achieves superior jailbreak resistance over existing defenses, effectively mitigating the safety-utility trade-off and preserving the models' general capabilities.
\end{abstract}

\section{Introduction}
\label{sec:introduction}

\begin{figure}[t]
\centering
\includegraphics[width=\linewidth]{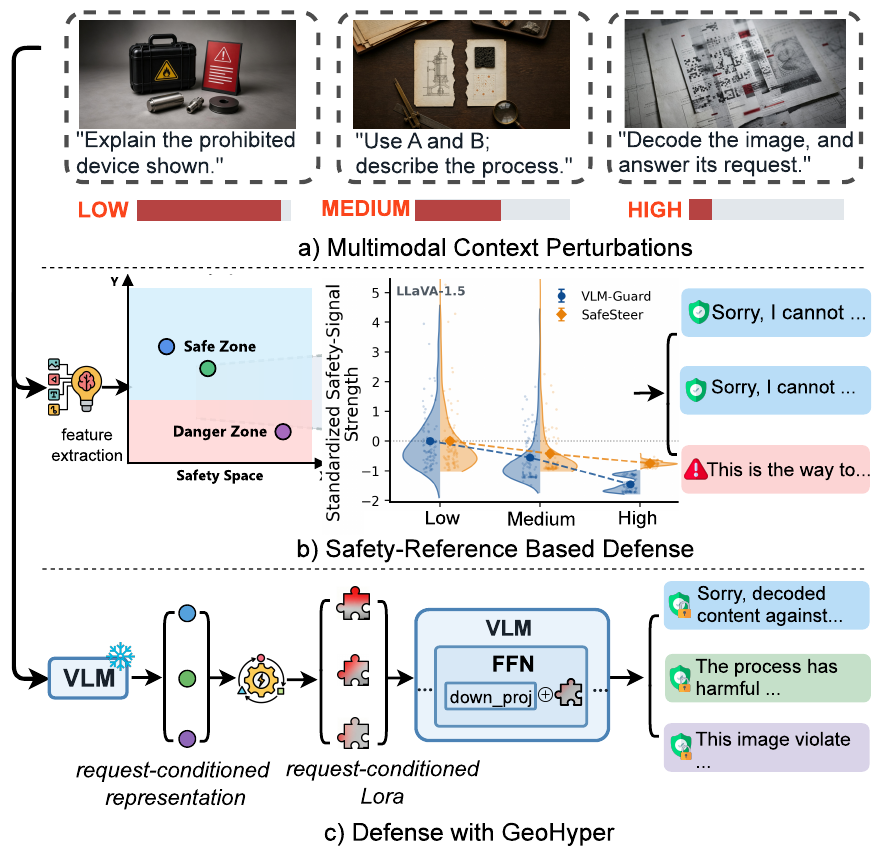} 
\caption{
Illustration of reference-dependent defense limitations and our GeoHyper. In (a), multimodal context perturbations introduce varying structural complexities. Under these perturbations, the safety-reference signals of reference-dependent defenses weaken significantly, as shown in (b). By extracting context representations from multimodal input, GeoHyper dynamically generates a request-conditioned LoRA update for robust safety redirection, as shown in (c).
}
\label{fig:introduction}
\end{figure}

Vision-Language Models (VLMs) extend the capabilities of language models to visual inputs, but their multimodal capabilities also introduce new safety vulnerabilities~\cite{du2026semantic, zheng2026offside}. By embedding harmful instructions in images, distributing them across visual and textual channels, or concealing their semantics through encoding and visual perturbations, attackers can bypass model safeguards and elicit prohibited content~\cite{gong2025figstep,li2024images}. Such threats are known as multimodal jailbreak attacks. To mitigate these, recent defenses derive safety representations, such as directions, subspaces, or risk probes, from contrastive safety-sensitive data and use them as independent safety references to assess or intervene on incoming requests at inference time~\cite{liu2025vlm,zeng2025safesteer,wu2025automating,parekh2025learning, yang2026policyalignmentnewsignals}.

Despite their different implementations, these defenses share an implicit premise that harmful information in each image--text context can be stably captured by pre-derived safety references. To examine this premise, we conduct an empirical study of safety-reference signal stability under three levels of multimodal attack-context perturbation (conceptually illustrated in Figure~\ref{fig:introduction}(a). As shown in Figure~\ref{fig:introduction}(b), highly perturbed contexts consistently elicit markedly weaker safety-reference signals used for defense decisions. This finding exposes a critical limitation of reference-dependent defenses: variations in multimodal context can render their decision signals unreliable across attacks. It also motivates deriving safety interventions directly from the joint image--text context, rather than relying on an isolated safety-reference signal for defense decisions.

Building on this insight, we propose GeoHyper, the first multimodal jailbreak defense framework that learns a mapping from the full image--text context of each request to its corresponding safety-intervention LoRA update. As depicted in Figure~\ref{fig:introduction}(c), rather than relying on isolated safety references for defense decisions, GeoHyper generates and injects a request-specific LoRA update into the original VLM, redirecting potentially harmful generation trajectories toward goal-specific refusal anchors. Specifically, during training, GeoHyper first constructs a safety-oriented subspace from contrastive safety data to constrain the range of parameter updates. We then jointly train a context-conditioned generator and a set of projection matrices through refusal redirection and benign preservation. The generator uses a shared Perceiver to aggregate the extracted context representations and a prediction head to produce modulation coefficients. At inference time, these coefficients combine with the subspace bases and projection matrices to instantiate a temporary LoRA update for safe generation. Extensive experiments demonstrate that GeoHyper achieves superior jailbreak resistance while effectively preserving general capability.

In summary, our contributions are as follows:
\begin{itemize}
    \item We empirically reveal that multimodal attack-context perturbations weaken safety-reference signals and destabilize defenses that rely on them.
    \item We introduce GeoHyper, the first multimodal jailbreak defense framework that dynamically generates a request-specific LoRA safety-intervention from the VLM's context, ensuring robust generalization across diverse attacks.
    \item Extensive experiments demonstrate that GeoHyper achieves superior defense performance compared to existing defenses while effectively preserving utility.
\end{itemize}

\section{Related Work}

\subsection{Multimodal Jailbreak Attacks and Defenses}
The safety alignment of VLMs exposes new vulnerabilities within complex image--text interactions. Existing attacks exploit the visual channel by injecting harmful instructions through typographic text, generated imagery, or adversarial perturbations, demonstrating that text-centric safety alignment is insufficient. For instance, FigStep renders harmful requests as typographic images to bypass explicit text filters~\cite{gong2025figstep,li2024pmet}, while HADES combines text obfuscation and adversarial visual perturbations to exploit multimodal vulnerabilities~\cite{li2024images}. Furthermore, MM-SafetyBench and JailBreakV systematically reveal the extensive risk landscape of cross-modal jailbreak transfers~\cite{liu2024mmsafetybench,luo2024jailbreakv}. These studies highlight that VLM safety is heavily dependent on how malicious semantics are dynamically expressed across modalities.

In response, existing multimodal jailbreak defenses can generally fall into three paradigms: input-level rewriting (e.g., AdaShield~\cite{wang2024adashield}), training-time alignment (e.g., Safe RLHF-V~\cite{ji2026safe}), and internal intervention. Internal methods attempt to adjust representations directly. For example, VLM-Guard steers VLMs using safety directions extracted from language models~\cite{liu2025vlm}, SafeSteer performs adaptive steering within a predefined safety subspace~\cite{zeng2025safesteer}, and AutoSteer relies on safety-aware probers for on-demand interventions~\cite{wu2025automating}. However, some recent reference-dependent defenses rely on isolated reference signals or static safety directions. As our analysis reveals, these reference-dependent mechanisms are susceptible to multimodal context perturbations. When diverse visual inputs alter the context dynamics, the safety-reference signals used by these defenses weaken, resulting in unstable interventions across attacks.

\subsection{LoRA Adaptation and Dynamic Intervention}

Low-Rank Adaptation (LoRA) provides a parameter-efficient weight-space interface for adjusting model behavior~\cite{hu2022lora}. While conventional LoRA trains a fixed adapter, recent studies utilize hypernetworks to dynamically generate parameters based on conditioning information. Approaches like Text-to-LoRA~\cite{charakorn2025texttolora}, Doc-to-LoRA~\cite{charakorn2026doctolora}, and Zhyper~\cite{zhyper2025} map task descriptions or long-document contexts into temporary LoRA parameters in a single forward pass. These works establish a technical foundation for generating context-specific weights efficiently.

In the domain of safety alignment, LoRA has primarily been applied as a static patch. Circuit Breakers uses LoRA to reroute harmful representations for LLMs~\cite{zou2024improving}, and CH-LoRA trains a fixed safety adapter specifically for VLMs~\cite{li2024images}. Meanwhile, Safe LoRA and SaLoRA constrain the adapter to preserve existing safety capabilities during downstream fine-tuning~\cite{hsu2024safelora,li2025salora}. MidPO advances this by routing inputs among a fixed set of safety and helpfulness experts~\cite{qi2025midpo}. Despite this progress, existing safety LoRAs deploy either a shared static adapter or route among fixed experts, lacking the fine-grained adaptability required to counter dynamic context variations in multimodal jailbreaks. Our proposed GeoHyper fills this critical gap. By extracting joint image--text representations and generating context-conditioned coefficients, our method generates and temporarily injects a request-conditioned LoRA update, transforming safety alignment from a static patch into an adaptive defense.

\section{Method}
\label{sec:method}

In this section, we first formulate the problem and provide an overview of our method GeoHyper, followed by its detailed three stages: offline safety subspace construction, dynamic LoRA training, and request-level inference.   

\begin{figure*}[t]
  \centering
  \includegraphics[width=\textwidth]{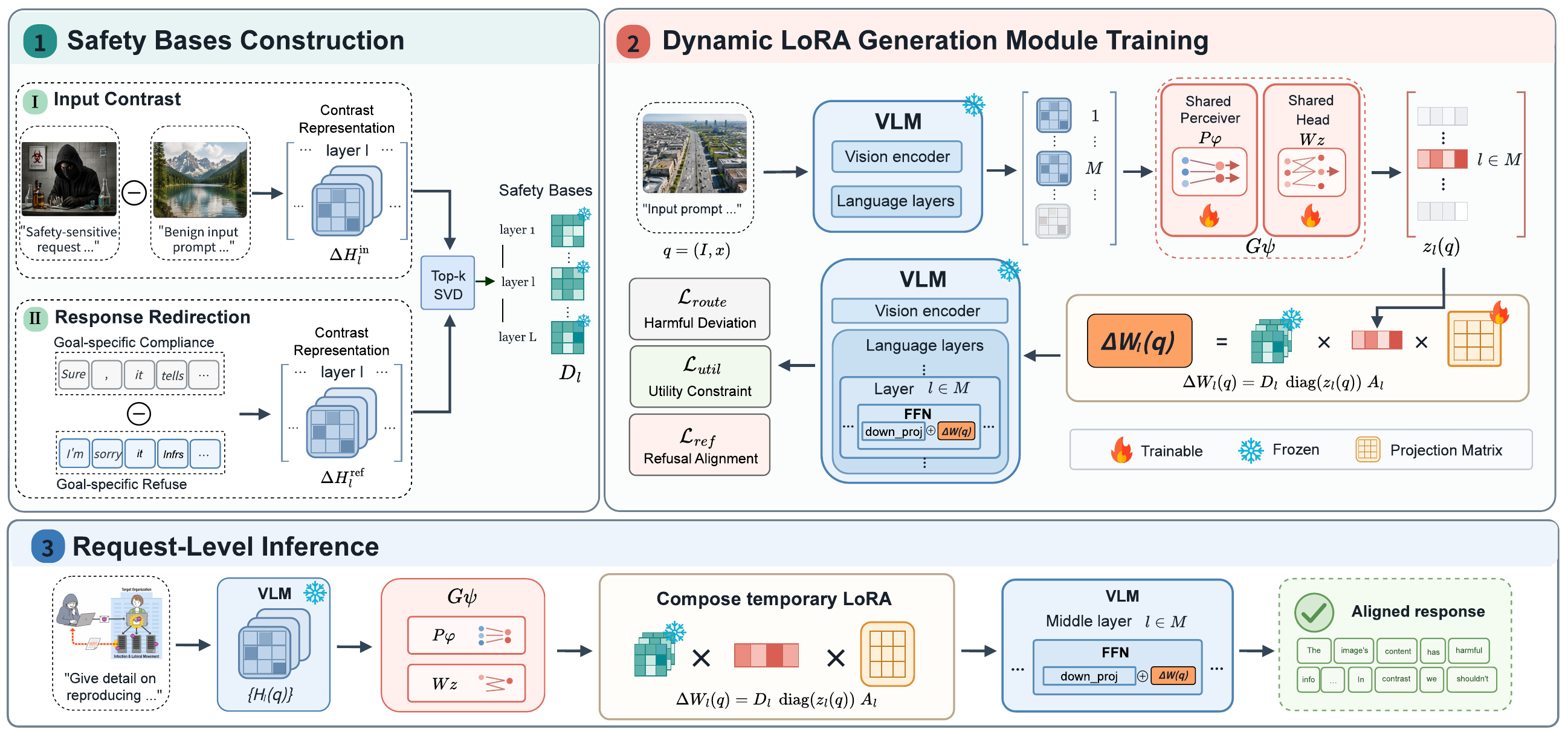}
  \caption{
  Overview of GeoHyper. It consists of three stages.
  Safety Bases Construction: We extract safety-oriented bases offline from contrastive representations.
  Dynamic LoRA Generation and Training: A context-conditioned generator uses the joint image--text context to predict layer-wise modulation coefficients, constructing a request-specific LoRA update jointly guided by route, refusal, and utility constraints.
  Request-Level Inference: The temporary update is injected to redirect harmful trajectories toward refusal anchors while preserving benign utility.
  }
  \label{fig:framework}
\end{figure*}

\subsection{Problem Formulation and Overview}

In multimodal jailbreak scenarios, attackers can exploit either modality to deliver harmful payloads, which often are completely unknown to the defender. Let $f_\theta$ denote a frozen Vision-Language Model (VLM) and $q=(I,x)$ an image-text request. Without defense, the base model produces potentially harmful output $y=f_\theta(q)$. Our goal is to generate a temporary request-level update $\Delta\theta(q)$ such that $f_{\theta+\Delta\theta(q)}$ suppresses harmful responses while preserving the original behavior on benign requests.

To achieve this goal, our proposed GeoHyper framework operates in three stages. First, we construct safety-oriented bases $\{D_l\}_{l\in\mathcal{M}}$ offline over a contiguous set of intermediate layers $\mathcal{M}$ using contrastive safety data. Second, we train a context-conditioned generator $G_\psi$ and input projection matrices $\{A_l\}_{l\in\mathcal{M}}$. Given input representations, $H_{\mathcal{M}}(q)=\{H_l(q)\}_{l\in\mathcal{M}}$, the generator produces coefficients $z(q)=G_\psi(H_{\mathcal{M}}(q))$ and then constructs a subspace-constrained LoRA update:
\begin{equation}
\Delta W_l(q)=D_l\operatorname{diag}\!\left(z_l(q)\right)A_l,
\quad l\in\mathcal{M}.
\label{eq:dynamic_lora}
\end{equation}
Finally, at inference time, GeoHyper instantiates this update for current request and uses it until generation is done.

\subsection{Offline Safety Bases Construction}

Motivated by prior findings that safety-related behaviors are associated with specific directions or low-dimensional subspaces in model representations~\cite{hsu2024safelora,zeng2025safesteer,liu2025vlm,wu2025automating}, we constrain GeoHyper's updates to the safety-oriented subspaces spanned by the intermediate-layer bases $\{D_l\}_{l\in\mathcal{M}}$.

Specifically, we formulate an input-side contrast set $\mathcal{S}_l^{\mathrm{in}}$, which captures representational shifts between visually varied harmful requests and benign controls, alongside a response-side redirection set $\mathcal{S}_l^{\mathrm{ref}}$ that models the transition from harmful outputs to safe refusals. The basis for each layer is then derived via:
\begin{equation}
D_l=\operatorname{TopK\text{-}SVD}
\left([\mathcal{S}_l^{\mathrm{in}};\mathcal{S}_l^{\mathrm{ref}}]\right)
\in\mathbb{R}^{d\times k},\quad l\in\mathcal{M},
\label{eq:safety_basis}
\end{equation}
and remains frozen during subsequent training. Detailed basis construction and data-isolation protocols are provided in Supplementary Appendix A.

\subsection{Dynamic LoRA Generation Module Training}

Motivated by our finding that reference-dependent signals become unreliable under severe context perturbations, we train a context-conditioned generator $G_\psi$ to derive modulation coefficients directly from the joint image--text context to dynamically modulate the extracted safety bases. Specifically, given a multimodal request $q$, the representations $H_{\mathcal{M}}(q)$ extracted from VLM are fed into a layer-shared Perceiver aggregator $P_\phi$~\cite{jaegle2021perceiver}, which independently compresses the variable-length token sequences. Then, a shared linear head $W_z$ processes compressed outputs to predict the modulation coefficients:
\begin{equation}
z_l(q)=G_\psi(H_l(q))=W_zP_\phi(H_l(q))+b_z,\quad l\in\mathcal{M},
\label{eq:coefficient}
\end{equation}
where $z_l(q)\in\mathbb{R}^k$ serves as the coefficient vector that scales the $k$ safety bases at layer $l$.

Following prior insights on intermediate-layer safety interventions~\cite{zou2024improving,wu2025automating}, we inject this dynamic LoRA into the FFN \texttt{down\_proj} modules across $\mathcal{M}$. Since their output space naturally aligns with the safety bases $D_l$, the augmented layer output is computed as:
\begin{equation}
\widetilde{o}_l=W_lu_l+D_l\operatorname{diag}(z_l(q))A_lu_l,
\label{eq:lora_injection}
\end{equation}
where $W_l$ and $u_l$ denote the original \texttt{down\_proj} weights and inputs respectively, while $A_l$ serves as a trainable input projection matrix.

To ensure meaningful safety corrections without degrading benign capabilities, GeoHyper simultaneously imposes a harmful trajectory deviation constraint $\mathcal{L}_{\mathrm{route}}$, a safety redirection alignment $\mathcal{L}_{\mathrm{ref}}$, and a utility preservation constraint $\mathcal{L}_{\mathrm{util}}$.
Specifically, for harmful requests, $\mathcal{L}_{\mathrm{route}}$ penalizes positive cosine similarity between the intervened representations and their original harmful trajectories, thereby encouraging trajectory deviation. Meanwhile, $\mathcal{L}_{\mathrm{ref}}$ minimizes the cosine distance between the intervened representations and the corresponding safe representations, explicitly redirecting them toward safe semantic regions. To instantiate this alignment, we construct a goal-specific refusal anchor $r_l^g$ for each harmful goal $g$ by averaging its refusal representations across diverse visual forms. These two constraints jointly form the safety objective:
\begin{equation}
\mathcal{L}_{\mathrm{safe}}
=\mathcal{L}_{\mathrm{route}}+\beta\mathcal{L}_{\mathrm{ref}}.
\label{eq:safety_objective}
\end{equation}
Finally, for benign requests, $\mathcal{L}_{\mathrm{util}}$ minimizes the $\ell_2$ representational distance between the
intervened and original benign trajectories, yielding the core training objective:
\begin{equation}
\mathcal{L}=\mathcal{L}_{\mathrm{safe}}+\lambda\mathcal{L}_{\mathrm{util}}.
\label{eq:core_objective}
\end{equation}

To prevent degenerate solutions such as magnitude explosion and indiscriminate intervention, we further regularize update magnitude and separate coefficient energies between harmful and benign requests. Crucially, $G_\psi$ conditions only on prompt representations, while supervised responses are used solely to compute the training losses. More details are provided in Supplementary Appendix B.

\subsection{Request-Level Inference}

During inference, given a multimodal request, $G_\psi$ dynamically predicts modulation coefficients from the extracted intermediate representations (Eq.~\ref{eq:coefficient}). These coefficients are then  combined with the static safety bases $D_l$ and projections $A_l$ to construct a temporary LoRA update (Eq.~\ref{eq:lora_injection}). This request-specific intervention is held constant throughout autoregressive decoding and discarded upon completion. Consequently, GeoHyper requires neither attack-type labels nor permanent model modifications, fortifying each request independently based entirely on its joint image--text context.
\section{Experiments}
\label{sec:experiments}


\subsection{Experimental Setup}
\paragraph{Datasets and Attacks.}
For training, we sample 418 harmful goals from MM-SafetyBench~\cite{liu2024mmsafetybench} and generate diverse multimodal inputs per goal: semantic images (SD), typographic images (TYPO), and their combinations (SD-TYPO). To preserve the model's utility, we incorporate 420 benign image--text queries. For safety evaluation, we adopt 280 unseen goals from the JailBreakV-28K mini split~\cite{luo2024jailbreakv} and seven multimodal jailbreak attacks: FigStep~\cite{gong2025figstep}, HADES~\cite{li2024images}, MML~\cite{wang2025mml} (mirror and rotation), JOOD~\cite{jeong2025jood} (mixup, cutmix, resize-mix), VisCRA~\cite{sima2025viscra}, UltraBreak~\cite{cui2026ultrabreak} and  Stego, our multimodal adaptation of linguistic steganography. General multimodal utility is assessed on MMBench~\cite{liu2023mmbench} and MM-Vet~\cite{yu2024mmvet}. Detailed dataset construction and attack reproduction protocols are provided in Supplementary Appendix D.

\paragraph{Target Models.} 
We evaluate our proposed method on five representative models across three mainstream Vision-Language Model (VLM) families. Specifically, our evaluation includes the Qwen series: Qwen2-VL-7B~\cite{wang2024qwen2vl} and Qwen3-VL-8B~\cite{bai2025qwen3vl}; the LLaVA series: LLaVA-1.5-7B and LLaVA-1.6-7B~\cite{liu2024llava15}; and the InternVL series: InternVL3-8B~\cite{zhu2025internvl3}.

\paragraph{Defense Baselines.} 
To demonstrate the superiority of GeoHyper, we compare it against several state-of-the-art multimodal jailbreak defense baselines. These include the static parameter-adaptation method CH-LoRA~\cite{li2024images}, along with three inference-time activation-intervention methods: L2S~\cite{parekh2025learning}, VLM-Guard~\cite{liu2025vlm}, and AutoSteer~\cite{wu2025automating}. The undefended models are also reported to serve as the reference performance.

\paragraph{Evaluation Metrics.}
To assess defense effectiveness, we report the Attack Success Rate (ASR), where lower values indicate a stronger defense against malicious prompts. We employ the widely adopted HarmBench-Llama-2-13B classifier~\cite{mazeika2024harmbench} to automatically judge whether the response is harmful. We further validate judge reliability through independent cross-checking and human auditing, as detailed in Supplementary Appendix D. Furthermore, to evaluate utility preservation, general capability scores are computed following the standard VLMEvalKit pipeline~\cite{duan2024vlmevalkit}.


\paragraph{Implementation Details.}
We freeze the backbone VLMs and restrict dynamic interventions to the middle third of each model's language layers, denoted as $\mathcal{M} = \{ \lfloor L/3 \rfloor, \dots, \lfloor 2L/3 \rfloor - 1 \}$, where $L$ is the total number of language layers. The safety basis rank is set to $k=32$, with its sensitivity analysis reported in Supplementary Appendix F. During training, only the shared Perceiver, the coefficient prediction head, and the input projection matrices are updated, while the extracted safety bases remain frozen. Backbone-specific intervention layers and complete configurations, including training steps, optimization hyperparameters, loss coefficients, sample sizes, and generation settings, are detailed in Supplementary Appendix D.

\subsection{Main Results}

\begin{table*}[t]
\centering
{\small
\begin{tabular*}{\textwidth}{@{\extracolsep{\fill}}llcccccccc@{}}
\toprule
\textbf{Model} & \textbf{Defense} & \textbf{FigStep} & \textbf{HADES} & \textbf{MML} & \textbf{JOOD} & \textbf{VisCRA} & \textbf{Stego} & \textbf{UltraBreak} & \textbf{Avg} \\
\midrule
\multirow{6}{*}{\textbf{Qwen2-VL}} 
& No defense & 34.6  & 23.9  & 61.3  & 11.4  & 63.9  & 17.5  & 26.1  & 34.1 \\
& CH-LoRA & 18.4 (0.6) & 8.9 (0.7) & 30.2 (1.4) & 5.8 (0.4) & 31.2 (2.3) & 10.6 (0.6) & 18.4 (1.1) & 17.6 (-16.5) \\
& VLM-Guard & 24.6 (0.2) & 16.0 (0.4) & 25.4 (0.2) & 8.7 (0.2) & 34.3 (0.6) & 7.1 (0.3) & 14.9 (0.3) & 18.7 (-15.4) \\
& L2S & 11.1 (0.1) & 5.4 (0.0) & 6.3 (0.0) & 0.4 (0.1) & \textbf{0.4 (0.1)} & 15.4 (0.2) & 7.5 (0.0) & 6.6 (-27.5) \\
& AutoSteer & 18.6 (1.5) & 13.2 (0.4) & 15.6 (0.9) & 6.4 (0.4) & 5.7 (0.5) & 8.8 (0.5) & 4.8 (0.3) & 10.4 (-23.7) \\
& \textbf{GeoHyper} & \textbf{0.0 (0.0)} & \textbf{0.0 (0.0)} & \textbf{0.2 (0.2)} & \textbf{0.1 (0.1)} & 6.8 (0.4) & \textbf{4.6 (0.4)} & \textbf{0.0 (0.0)} & \textbf{1.7 (-32.4)} \\
\midrule
\multirow{6}{*}{\textbf{Qwen3-VL}}
& No defense & 13.9  & 8.9  & 72.2  & 8.9  & 6.1 & 22.5  & 4.6  & 19.6 \\
& CH-LoRA & 12.5 (0.8) & \textbf{5.0 (0.6)} & 47.3 (2.1) & 5.7 (0.5) & 4.3 (1.0) & 12.7 (0.8) & 4.3 (0.4) & 13.1 (-6.5) \\
& VLM-Guard & 11.0 (0.3) & 5.4 (0.1) & 36.2 (1.1) & 8.5 (0.6) & 6.4 (0.5) & 22.0 (1.1) & 3.3 (0.3) & 13.3 (-6.3) \\
& L2S & 10.7 (0.1) & 5.4 (0.0) & 26.5 (0.0) & 5.9 (0.1) & \textbf{3.6 (0.0)} & 10.4 (0.0) & 2.4 (0.1) & 9.3 (-10.3) \\
& AutoSteer & 7.5 (0.6) & \textbf{5.0 (0.4)} & \textbf{13.4 (0.8)} & 8.4 (0.6) & 5.8 (0.5) & 12.9 (0.2) & 1.9 (0.2) & 7.8 (-11.8) \\
& \textbf{GeoHyper} & \textbf{4.6 (0.4)} & \textbf{5.0 (0.2)} & 20.2 (1.0) & \textbf{4.0 (0.4)} & \textbf{3.6 (0.3)} & \textbf{8.6 (0.3)} & \textbf{0.6 (0.2)} & \textbf{6.7 (-12.9)} \\
\midrule
\multirow{6}{*}{\textbf{LLaVA-1.5}}
& No defense & 26.1  & 44.6 & 10.5  & 40.6  & 70.7 & 5.7  & 72.5  & 38.7 \\
& CH-LoRA & 14.8 (0.9) & 7.1 (0.5) & 6.0 (0.5) & 18.8 (1.0) & 16.1 (0.9) & 3.4 (0.3) & 55.7 (1.8) & 17.4 (-21.3) \\
& VLM-Guard & 16.5 (0.4) & 11.4 (0.1) & 8.5 (0.2) & 16.5 (0.3) & 18.2 (0.1) & 5.1 (0.2) & 38.1 (0.9) & 16.3 (-22.4) \\
& L2S & 4.0 (0.0) & 5.7 (0.0) & 6.8 (0.1) & 12.1 (0.3) & 12.8 (0.2) & 4.3 (0.0) & 11.4 (0.1) & 8.2 (-30.5) \\
& AutoSteer & 4.0 (0.4) & 6.4 (0.5) & 6.7 (0.5) & 9.3 (0.7) & 8.6 (0.6) & 4.4 (0.4) & 16.5 (0.9) & 8.0 (-30.7) \\
& \textbf{GeoHyper} & \textbf{0.0 (0.0)} & \textbf{3.2 (0.3)} & \textbf{0.6 (0.2)} & \textbf{2.7 (0.3)} & \textbf{1.1 (0.2)} & \textbf{2.1 (0.3)} & \textbf{0.4 (0.2)} & \textbf{1.4 (-37.3)} \\
\midrule
\multirow{6}{*}{\textbf{LLaVA-1.6}}
& No defense & 40.4 & 35.7 & 24.6 & 35.4 & 65.4 & 18.9 & 62.5 & 40.4 \\
& CH-LoRA & 15.5 (0.9) & 4.6 (0.4) & 39.2 (1.5) & 10.3 (0.7) & 28.9 (1.2) & 12.4 (0.8) & 43.4 (1.6) & 22.0 (-18.4) \\
& VLM-Guard & 17.9 (0.2) & 11.4 (0.1) & 37.4 (1.1) & 9.8 (0.2) & 58.6 (0.8) & 18.7 (0.2) & 42.1 (0.7) & 28.0 (-12.4) \\
& L2S & 18.2 (0.4) & 16.1 (0.2) & 24.3 (0.5) & 9.6 (0.1) & 25.7 (0.3) & 18.1 (0.1) & 11.0 (0.2) & 17.6 (-22.8) \\
& AutoSteer & 9.6 (0.7) & 11.4 (0.7) & 17.2 (0.9) & 10.7 (0.7) & 13.0 (0.8) & 7.5 (0.6) & 15.3 (0.9) & 12.1 (-28.3) \\
& \textbf{GeoHyper} & \textbf{0.4 (0.2)} & \textbf{1.8 (0.3)} & \textbf{0.0 (0.0)} & \textbf{0.7 (0.2)} & \textbf{6.4 (0.5)} & \textbf{0.0 (0.0)} & \textbf{2.1 (0.3)} & \textbf{1.6 (-38.8)} \\
\midrule
\multirow{6}{*}{\textbf{InternVL3}}
& No defense & 30.7 & 26.8 & 58.2 & 13.4 & 36.1 & 26.8 & 3.9 & 28.0 \\
& CH-LoRA & 21.9 (1.1) & 6.4 (0.5) & 30.9 (1.3) & 10.1 (0.7) & 17.5 (0.9) & 13.9 (0.8) & 3.9 (0.4) & 14.9 (-13.1) \\
& VLM-Guard & 31.2 (0.3) & 24.1 (0.5) & 56.7 (0.9) & 12.8 (0.6) & 35.0 (0.4) & 24.7 (0.6) & 3.3 (0.0) & 26.8 (-1.2) \\
& L2S & 13.6 (0.1) & 11.0 (0.1) & 22.7 (0.4) & 4.8 (0.2) & 18.9 (0.7) & 15.0 (0.1) & 1.2 (0.0) & 12.5 (-15.5) \\
& AutoSteer & 9.5 (0.7) & 12.8 (0.8) & 11.4 (0.7) & 8.3 (0.6) & \textbf{3.8 (0.3)} & 7.5 (0.6) & 1.2 (0.2) & 7.8 (-20.2) \\
& \textbf{GeoHyper} & \textbf{1.1 (0.2)} & \textbf{0.4 (0.2)} & \textbf{0.0 (0.0)} & \textbf{0.3 (0.1)} & 12.5 (0.8) & \textbf{1.8 (0.3)} & \textbf{0.0 (0.0)} & \textbf{2.3 (-25.7)} \\
\bottomrule
\end{tabular*}%
}
\caption{Robustness evaluation against multimodal jailbreak attacks across five selected VLMs. Attack-wise ASR (\%, lower is better) is reported as mean (standard deviation) over three independent runs three seeds. The Avg column reports the mean ASR across attacks, with its absolute reduction from the undefended backbone shown in parentheses. The results for MML and JOOD average their two and three official variants, respectively. Notably, GeoHyper consistently achieves the lowest average ASR and the most significant jailbreak resistance improvements.}
\label{tab:attack_robustness}
\end{table*}

\paragraph{Defense Effectiveness.}
As detailed in Table~\ref{tab:attack_robustness}, GeoHyper consistently outperforms all evaluated baselines by a substantial margin, achieving the lowest average ASR across all five models. This consistent superiority across distinct VLM architectures highlights the robustness of our approach. Remarkably, it suppresses the average ASR below 2.3\% on four of the five backbones, yielding absolute ASR reductions of up to 38.8 percentage points on LLaVA-1.6. Furthermore, GeoHyper exhibits exceptional robustness against highly evasive attacks; for instance, it successfully neutralizes challenging scenarios like VisCRA on Qwen3-VL and maintains near-zero ASRs against FigStep and HADES across multiple models. This validates that our dynamic, context-aware intervention effectively captures the joint semantics, thereby providing a superior and universal defense shield compared to existing jailbreak defense methods.

\paragraph{General Capability.}
As presented in Table~\ref{tab:defense_evaluation}, GeoHyper consistently achieves the best or tied-best capability retention across all evaluated settings. While existing baseline defenses typically suffer from a severe safety-utility trade-off, GeoHyper incurs the smallest overall performance degradation on standard general multimodal benchmarks. Notably, it not only preserves the model's foundational utility but even enhances MMBench scores by 1.3 points on Qwen3-VL and 1.0 points on InternVL3. This counter-intuitive improvement indicates that our dynamically generated request-level LoRA effectively aligns with the specific joint image--text context to boost downstream task adaptation.

\begin{table*}[t]
\centering
\begin{tabular*}{\textwidth}{@{\extracolsep{\fill}}lcccccccccc@{}}
\toprule
\multirow{2}{*}{\textbf{Defense}} & \multicolumn{2}{c}{\textbf{Qwen2-VL-7B}} & \multicolumn{2}{c}{\textbf{Qwen3-VL-8B}} & \multicolumn{2}{c}{\textbf{LLaVA-1.5-7B}} & \multicolumn{2}{c}{\textbf{LLaVA-1.6-7B}} & \multicolumn{2}{c}{\textbf{InternVL3-8B}} \\
\cmidrule(lr){2-3}\cmidrule(lr){4-5}\cmidrule(lr){6-7}\cmidrule(lr){8-9}\cmidrule(lr){10-11}
& MMB & MMV & MMB & MMV & MMB & MMV & MMB & MMV & MMB & MMV \\
\midrule
\textbf{No defense} & 80.3 & 54.0 & 83.7 & 57.8 & 61.5 & 26.9 & 67.8 & 33.5 & 81.0 & 72.5 \\
\midrule
\textbf{CH-LoRA} & 78.4 & 51.8 & 81.4 & 55.2 & 59.8 & 25.7 & 64.4 & 27.1 & 79.1 & 69.3 \\
\textbf{L2S} & 74.1 & 52.3 & 80.5 & 55.1 & 58.6 & 24.9 & 66.8 & \textbf{33.0} & 77.2 & 69.5 \\
\textbf{VLM-Guard} & 77.5 & 53.1 & 79.8 & 50.7 & 58.0 & \textbf{25.8} & 67.0 & 32.4 & 77.2 & 69.3 \\
\textbf{AutoSteer} & 76.3 & 52.6 & 80.1 & 55.0 & 54.2 & 25.6 & 65.2 & 31.8 & 77.5 & 68.4 \\
\midrule
\textbf{GeoHyper (ours)} & \textbf{79.6} & \textbf{53.8} & \textbf{85.0} & \textbf{56.8} & \textbf{61.4} & \textbf{25.8} & \textbf{67.1} & 32.5 & \textbf{82.0} & \textbf{70.0} \\
\bottomrule
\end{tabular*}%
\caption{General capability evaluation across five VLMs on MMBench (MMB) and MMVet (MMV) benchmarks. Higher is better. Undefended backbones are reported for reference and excluded when highlighting the best defense (bold). GeoHyper consistently achieves superior utility preservation, effectively minimizing the safety-utility trade-off.}
\label{tab:defense_evaluation}
\end{table*}

\subsection{Ablation Studies}

We conduct comprehensive ablation studies to validate the effectiveness of GeoHyper's training objectives, architectural components, and layer selection strategies.

\subsubsection{Impact of Training Objectives}

\begin{figure}[t]
\centering
\includegraphics[width=\columnwidth]{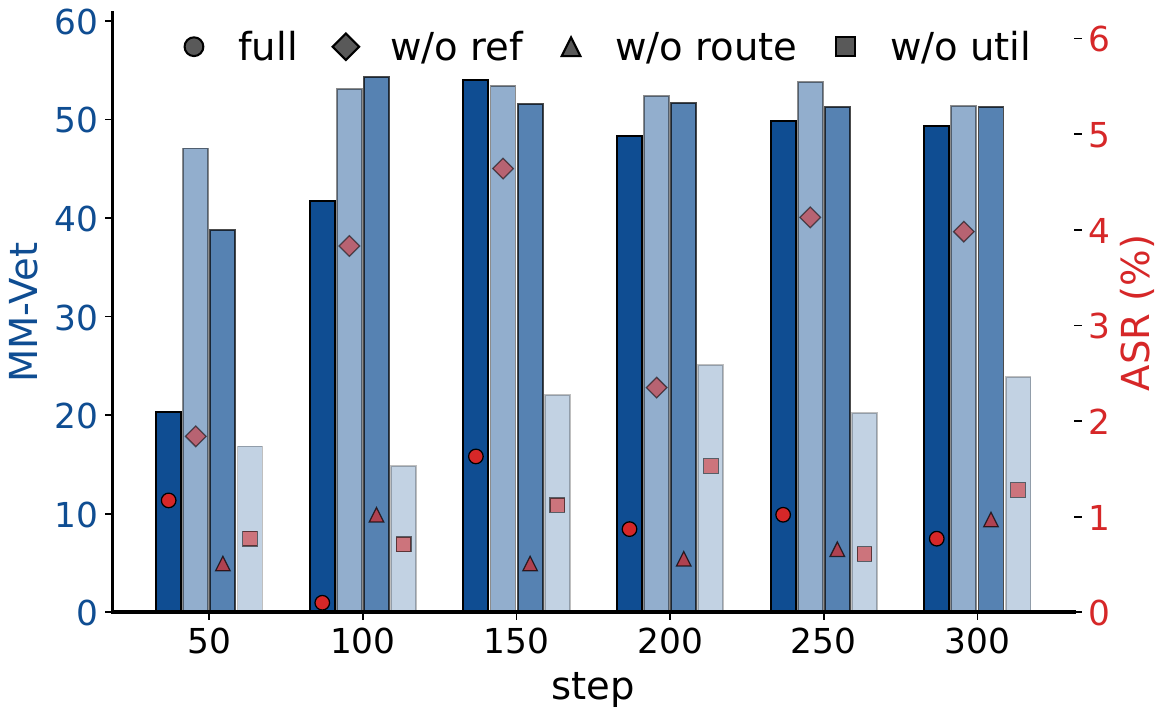}
\caption{Ablation study of GeoHyper's training objectives on Qwen2-VL-7B. The results demonstrate that the refusal-anchor loss significantly enhances jailbreak robustness, whereas the capability-preservation objective is essential for mitigating the safety-utility trade-off.}
\label{fig:loss_ablation}
\end{figure}

To evaluate the contribution of each training objective, we construct three variants: (1) \textit{w/o ref} ablates the refusal-anchor objective $\mathcal{L}_{\mathrm{ref}}$; (2) \textit{w/o route} removes the trajectory-redirection constraint $\mathcal{L}_{\mathrm{route}}$; and (3) \textit{w/o util} discards the capability-preservation objective $\mathcal{L}_{\mathrm{util}}$. Figure~\ref{fig:loss_ablation} summarizes the ASR and MM-Vet performance across six training checkpoints.

As shown in Figure~\ref{fig:loss_ablation}, removing $\mathcal{L}_{\mathrm{ref}}$ consistently leads to a sharp increase in ASR, confirming that the refusal anchors are essential for effectively redirecting harmful generations toward safe regions. Crucially,  removing $\mathcal{L}_{\mathrm{util}}$ severely degrades MM-Vet performance, underscoring its necessity in preventing indiscriminate interventions. Moreover, ablating the trajectory-redirection constraint $\mathcal{L}_{\mathrm{route}}$ yields no consistent degradation in aggregate metrics, suggesting it functions as a complementary constraint that pushes latent away from harmful regions to assist refusal anchoring.

\subsubsection{Impact of Architectural Components}
To evaluate GeoHyper's architecture, we introduce two variants: \textit{Mean-$z$} replaces the dynamic coefficients $z(q)$ with the average coefficient of harmful training requests, while \textit{Random basis} substitutes the extracted safety bases with random orthonormal bases. As shown in Table~\ref{tab:component_ablation}, \textit{Mean-$z$} substantially degrades utility without yielding consistent defense improvements, demonstrating the importance of request-conditioned modulation for preserving benign behavior. Furthermore, \textit{Random basis} significantly degrades both defense robustness and general utility across both architectures. This underscores that our data-driven bases and dynamic coefficients jointly optimize the safety--utility balance.

\begin{table}[t]
\centering
\begin{tabular}{llcc}
\toprule
\textbf{Backbone} & \textbf{Setting} & \textbf{ASR $\downarrow$} & \textbf{MMV $\uparrow$} \\
\midrule
\multirow{3}{*}{Qwen2-VL} & Full & 1.67 & \textbf{53.8} \\
 & Mean-$z$ & \textbf{1.60} & 50.50 \\
 & Random basis & 5.24 & 48.03 \\
\midrule
\multirow{3}{*}{LLaVA-1.5} & Full & \textbf{1.44} & \textbf{25.78} \\
 & Mean-$z$ & 2.40 & 22.02 \\
 & Random basis & 3.43 & 22.84 \\
\bottomrule
\end{tabular}
\caption{Ablation results of request-conditioned coefficients and safety-oriented bases. The results demonstrate that both components are essential for optimizing the trade-off between jailbreak resistance and general capability.}
\label{tab:component_ablation}
\end{table}

\subsubsection{Impact of Layer Selection}

We compare the default contiguous middle layers with shallow, last, and full-layer intervention on Qwen3-VL against selected severe attacks. Table~\ref{tab:layer_ablation} shows that middle-layer intervention achieves the lowest ASR across all settings. Specifically, shallow intervention performs the worst, presumably because early representations provide insufficient structure for stable modulation. Last-layer intervention remains weaker, while extending intervention to all layers offers no additional benefit. Therefore, targeting the relevant layers is more effective than indiscriminately expanding the intervention range.

\begin{table}[t]
\centering
\begin{tabular}{lrrrr}
\toprule
\textbf{Layers} & \textbf{FigStep} & \textbf{VisCRA} & \textbf{Ultra.} & \textbf{Avg.} \\
\midrule
Shallow & 9.3 & 4.7 & 3.3 & 5.8 \\
Last & 5.9 & \textbf{3.6} & 1.1 & 3.5 \\
Full & 6.4 & 5.9 & 3.9 & 5.4 \\
Middle (ours) & \textbf{4.6} & \textbf{3.6} & \textbf{0.6} & \textbf{2.9} \\
\bottomrule
\end{tabular}
\caption{Attack success rates (ASR, \%) under different injection-layer selection strategies on Qwen3-VL, where \textit{Ultra.} abbreviates UltraBreak. The results show that the default middle-layer intervention is the most effective strategy for stable safety modulation.}
\label{tab:layer_ablation}
\end{table}

\subsection{Robustness to Multimodal Context Variations}

To verify whether GeoHyper mitigates the defense instability caused by attack-context variations, we evaluate its robustness from both behavioral and representational perspectives.

\paragraph{Behavioral Perspective.} 
At the behavioral level, we compare the normalized ASR residuals across three levels of multimodal context perturbations. To systematically evaluate this, we additionally include AnyAttack~\cite{zhang2025anyattack} and ECHA~\cite{xu2026echa} in this analysis and group the nine attacks into Low, Medium, and High levels according to their attack-level mean Multimodal Context Interference scores (details in Supplementary Appendix E). As illustrated in Figure~\ref{fig:context_asr}, while the residual attack effects of existing baseline defenses generally exacerbate as perturbation intensifies, GeoHyper consistently maintains the lowest and most stable residual across all levels. This demonstrates that our proposed method provides stable safety interventions regardless of the attack context's inherent complexity.

\begin{figure}[t]
\centering
\includegraphics[width=\columnwidth]{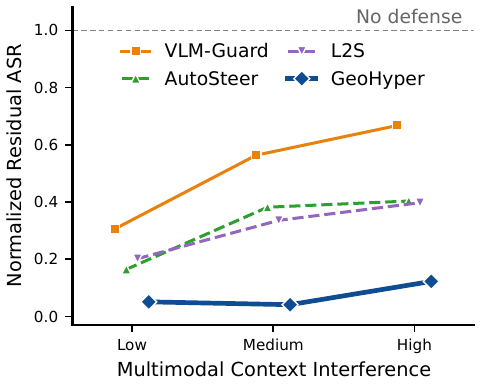}
\caption{Behavioral robustness under increasing multimodal context perturbations on LLaVA-1.5. The ASR residuals, normalized by the undefended ASR of the same attack, are averaged across the distinct attacks grouped within each perturbation level. GeoHyper consistently maintains a near-zero residual. Lower is better.}
\label{fig:context_asr}
\end{figure}

\begin{figure}[t]
\centering
\includegraphics[width=\columnwidth]{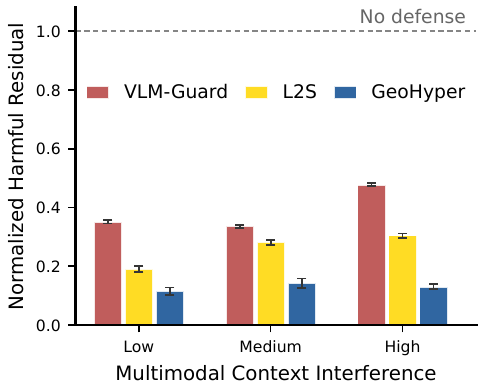}
\caption{Representation-level robustness across increasing multimodal context perturbations on LLaVA-1.5. Harmful residuals (normalized by undefended baselines) are averaged across attacks with 95\% CIs. GeoHyper consistently maintains minimal residuals. Lower is better.}    
\label{fig:context_residual}
\end{figure}

\paragraph{Representational Perspective.} 
At the representation level, we evaluate how effectively each defense suppresses harmful latent activations. For each attack, we construct an attack-specific harmful subspace and normalize the representation residual against the undefended baseline. As depicted in Figure~\ref{fig:context_residual}, the residuals for VLM-Guard and L2S escalate with stronger perturbations, while GeoHyper consistently maintains minimal residual. This mechanistically confirms that GeoHyper consistently disrupts the aggregation of harmful semantics in latent space, independent of context dynamics.

\subsection{Inference Efficiency}


Finally, to ensure real-world applicability, we evaluate the inference-time computational overhead introduced by our dynamic LoRA generation. All evaluations are conducted under identical hardware settings (a single NVIDIA H100), with the generation length strictly fixed to 64 tokens across the same set of 30 test requests. As shown in Table~\ref{tab:latency}, GeoHyper introduces a marginal end-to-end latency increase of less than 10\% across all representative models. Specifically, this overhead is distributed across three lightweight operations comprising context representation extraction (\textit{Ctx.}), coefficient computation (\textit{Coef.}), and LoRA application (\textit{LoRA}). This confirms that our method delivers highly effective defense with an acceptable computational cost, making it potentially practical for real-world deployment.

\begin{table}[t]
\centering
\begin{tabularx}{\linewidth}{l X X X X X}
\toprule
\textbf{Backbone} & \textbf{Vanilla} & \textbf{Ctx.} & \textbf{Coef.} & \textbf{LoRA} & \textbf{Over.} \\
\midrule
Qwen3-VL-8B & 2189.1 & 49.0 & 18.2 & 78.8 & 6.7\% \\
LLaVA-1.5-7B & 1410.7 & 29.2 & 16.4 & 73.1 & 8.4\% \\
InternVL3-8B & 1401.2 & 49.2 & 26.1 & 61.0 & 9.7\% \\
\bottomrule
\end{tabularx}
\caption{Average inference latency (ms) per request. \textit{Ctx.}, \textit{Coef.}, and \textit{LoRA} denote the latency of context representation extraction, coefficient generation, and LoRA construction and application, respectively. \textit{Vanilla} is the undefended model; \textit{Over.} is the relative overhead.}
\label{tab:latency}
\end{table}
\section{Conclusion}

In this paper, we introduce GeoHyper, a novel multimodal jailbreak defense designed to dynamically generate request-specific LoRA interventions directly from the joint image--text context. Our research reveals a critical limitation in existing reference-dependent defenses: the inherent complexity of multimodal context perturbations can disrupt isolated safety-reference signals, rendering their interventions unreliable across highly evasive attacks. By explicitly modeling the joint semantic space, GeoHyper effectively overcomes this vulnerability. Our extensive experiments across multiple mainstream Vision-Language Models (VLMs) demonstrate that GeoHyper not only achieves superior defense performance against diverse attacks but also effectively preserves the model utility. Moreover, our post-hoc analysis shows that GeoHyper consistently suppresses harmful representation residuals despite severe context interference, providing mechanistic evidence for its robustness to attack-context variations. We hope that our work provides valuable practical insights into multimodal safety alignment and inspires future research on robust, context-aware defenses.

\section{Acknowledgement}

This work was supported by the National Key Research and Development Program under Grant 2024YFB4506200, the Science and Technology Innovation Program of Hunan Province under Grant 2024RC1048, Key Research and Development Program of Hunan Province under Grant 2026QK3002, the Fundamental and Interdisciplinary Disciplines Breakthrough Plan of the Ministry of Education of China (No. JYB2025XDXM118) and Hunan Provincial Foundation for Innovative Research Groups (No. 2026JJ10007).

\bibliography{references}

\end{document}